\documentclass[letterpaper]{article} 
\immediate\pdfobj stream attr {/N 3} file {sRGB.icc}
\edef\srgbObject{\the\pdflastobj\space 0 R}
\pdfcatalog{/Lang (en) /OutputIntents [<< /Type /OutputIntent
  /S /GTS_PDFA1 /OutputConditionIdentifier (sRGB IEC61966-2.1)
  /Info (sRGB IEC61966-2.1) /DestOutputProfile \srgbObject >>]}
\begingroup
\immediate\pdfobj stream attr {/Type /Metadata /Subtype /XML} {%
<x:xmpmeta xmlns:x="adobe:ns:meta/">
<rdf:RDF xmlns:rdf="http://www.w3.org/1999/02/22-rdf-syntax-ns\string#">
<rdf:Description rdf:about="" xmlns:pdfaid="http://www.aiim.org/pdfa/ns/id/"
  xmlns:dc="http://purl.org/dc/elements/1.1/">
<pdfaid:part>2</pdfaid:part><pdfaid:conformance>B</pdfaid:conformance>
<dc:format>application/pdf</dc:format>
</rdf:Description></rdf:RDF></x:xmpmeta>}
\pdfcatalog{/Metadata \the\pdflastobj\space 0 R}
\endgroup
\usepackage{aaai2027}  
\usepackage[hyphens]{url}  
\usepackage{graphicx} 
\usepackage{natbib}  
\usepackage{caption} 
\usepackage{algorithm}
\usepackage{algorithmic}
\usepackage{amsmath}
\usepackage{tabularx}

\usepackage{newfloat}
\usepackage{listings}
\DeclareCaptionStyle{ruled}{labelfont=normalfont,labelsep=colon,strut=off} 
\floatstyle{ruled}
\newfloat{listing}{tb}{lst}{}
\floatname{listing}{Listing}

\usepackage{booktabs}

\title{OFIM: An Optical Flow-Driven Frame Interpolation Model for Infrared-Visible Video Fusion}
\author{
    Xinyang Deng\textsuperscript{\rm 1}, Zeyu Wang\textsuperscript{\rm 1}\corresponding, Kedi Lyu\textsuperscript{\rm 2}
}
\affiliations{
    \textsuperscript{\rm 1}College of Computer Science and Engineering, Dalian Minzu University, Dalian 116600, China\\
     \textsuperscript{\rm 2}College of Computer Science and Technology, Jilin University, Changchun 130012, China\\
    \{xinyang, 20231578\}@dlnu.edu.cn, kdlyu@jlu.edu.cn
}

\begin{document}

\maketitle

\begin{abstract}

Infrared-visible video fusion (IVVF) combines infrared thermal information and visible textures into fused videos. However, existing IVVF methods cannot generate fused frames when both source modalities are missing. Directly applying RGB video interpolation faces two challenges: (1) RGB interpolation methods may blur thermal boundaries and oversmooth temporal variations, especially under consecutive frame loss; and (2) fused frames lack unique physical ground truth because their appearance depends on the fusion algorithm. To address these challenges, we propose OFIM, an optical flow-driven frame interpolation model for IVVF. OFIM consists of bidirectional flow candidate construction (BFCC), infrared feature extraction (IFE), and optical flow correction and fused-frame reconstruction (OFF). BFCC derives target-position flows from the bidirectional motion between two known fused frames and propagates their content to construct two candidates, helping preserve the observed fusion appearance. IFE extracts features from the corresponding known infrared frames, providing thermal guidance for flow correction. OFF employs Spatial Mamba to predict corrected sampling flows to the initial flows and blending weights, and uses the corrected flows to reconstruct the missing fused frames. During training, we introduce a self-supervised strategy that regularizes candidate weights with a temporal prior and reconstructs each known frame from the opposite-side candidate, without using fused-frame targets at the missing positions. Experimental results demonstrate state-of-the-art performance.

\end{abstract}

 \begin{links}
	\link{Code}{https://github.com/dxy101316/OFIM}
\end{links}

\section{Introduction}

Infrared-visible video fusion (IVVF) combines complementary features from visible and infrared frames to generate temporally consistent fused videos \cite{VideoFusion}. However, existing methods rely on a strong assumption that all paired visible and infrared frames are available. In real-world scenarios, sensor frame drops, transmission interruptions, or storage corruption may cause both modalities to be lost \cite{shang2023joint, liu2026degradation}. When these source frames are missing, existing methods fail to generate the corresponding fused results, causing temporal discontinuities in the fusion video \cite{li2026loop, li2026drfusion,11515008}. This motivates an underexplored question: When both RGB and IR frames are unavailable, can the missing fused frames be interpolated?
\begin{figure}[t]
	\centering
	\includegraphics[width=1\columnwidth]{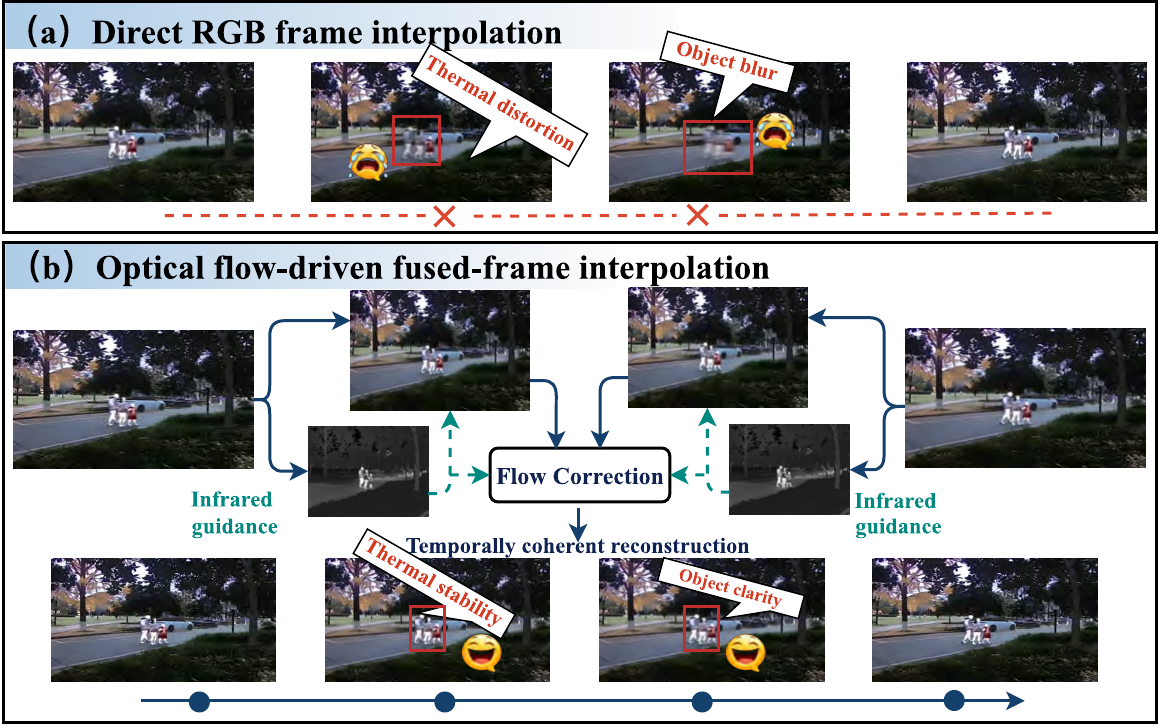} 
	\caption{(a) Directly applying RGB interpolation methods to fused videos may cause moving-object blurring and inaccurate thermal-intensity variation. (b) OFIM propagates observed fused content with optical flow and refines the initial motion using infrared guidance.}
	\label{fig1}
\end{figure}

A natural solution is to directly adapt RGB video frame interpolation (VFI) methods to fused videos. However, this strategy faces two challenges. (1) RGB interpolation methods suffer from inherent limitations when modeling thermal information. Unlike RGB frames, fusion frames are typically characterized by weak spatial textures but strong thermal contrast~\cite{MetaFusion, DCEvo}. Directly applying these methods tends to blur moving objects or fail to recover temporal variations in thermal intensity when consecutive frames are lost, as shown in Figure~\ref{fig1}(a). (2) Fused frames have no unique physical ground truth since their appearance depends on the fusion algorithm \cite{wang2026}. Specifically, different fusion models exhibit varying preferences in terms of brightness distribution, detail preservation, and thermal enhancement \cite{Tang2026DSPFusion, zhang2025omnifuse, zhang2026dpafuse}. Thus, supervising an interpolation model with outputs from a particular fusion method may bias it toward that specific fusion style. Besides, practical IVVF systems require efficient recovery of consecutive missing frames \cite{Tang2024C2RF}. When consecutive frames are lost, the model needs to recover multiple fused frames within a short time, making heavy interpolation models unsuitable for deployment.

To address these challenges, we propose OFIM, an optical-flow-driven frame interpolation model for IVVF. OFIM consists of three stages: bidirectional flow candidate construction (BFCC), infrared feature extraction (IFE), and optical flow correction and fused-frame reconstruction (OFF). 

To solve the first challenge, BFCC exploits optical flow \cite{10377419} to generate motion-consistent candidates from the observed fused frames. Since the candidates are generated by warping the known fused frames with optical flow, they effectively preserve the existing fusion appearance, thereby escaping the constraints imposed by the specific style of the fusion model~\cite{zhao2025spike, FS-Diff, 11162636}. However, optical flow may be inaccurate under large displacements, causing thermal information to be blurred in the initial candidates~\cite{11360576}. To overcome this limitation, IFE extracts infrared features and aligns them with each missing position, providing thermal guidance for subsequent flow correction and frame reconstruction. Finally, OFF adopts a Mamba-based flow correction network to address motion inconsistencies caused by inaccurate initial flows. Its efficient sequence modeling captures long-range spatial dependencies, enabling flow correction in unreliable regions. To address the second challenge, we introduce a self-supervised strategy without missing fused-frame ground truth. We constrain candidate weights using temporal position and candidate differences, while reconstructing each known boundary frame from the opposite-side candidate to supervise flow correction. Since OFIM corrects optical-flow errors rather than directly synthesizing missing frames with a heavy network, it achieves high efficiency.

Our contributions are fourfold. (1) We investigate the recovery of consecutive missing fused frames in infrared-visible video fusion using only the available boundary fused frames and their corresponding infrared observations. (2) We propose an optical flow-driven model with infrared-guided residual correction. It transports observed fused content to missing positions through explicit motion correspondences and uses flow-aligned infrared features to guide bounded correction of unreliable flows. This design preserves fusion appearance while correcting local motion errors around thermal targets. (3) We introduce a self-supervised learning strategy without missing-frame GT. We design a bidirectional cross-reconstruction loss and a candidate-weight prior loss to supervise residual flow correction and regularize candidate blending, respectively, thereby promoting temporal consistency across the reconstructed fused-video sequence. (4) Extensive experiments demonstrate that OFIM achieves state-of-the-art interpolation and fusion quality with high computational efficiency, highlighting its potential for large-scale deployment.
\begin{figure*}[t]
	\centering
	\includegraphics[width=1\textwidth]{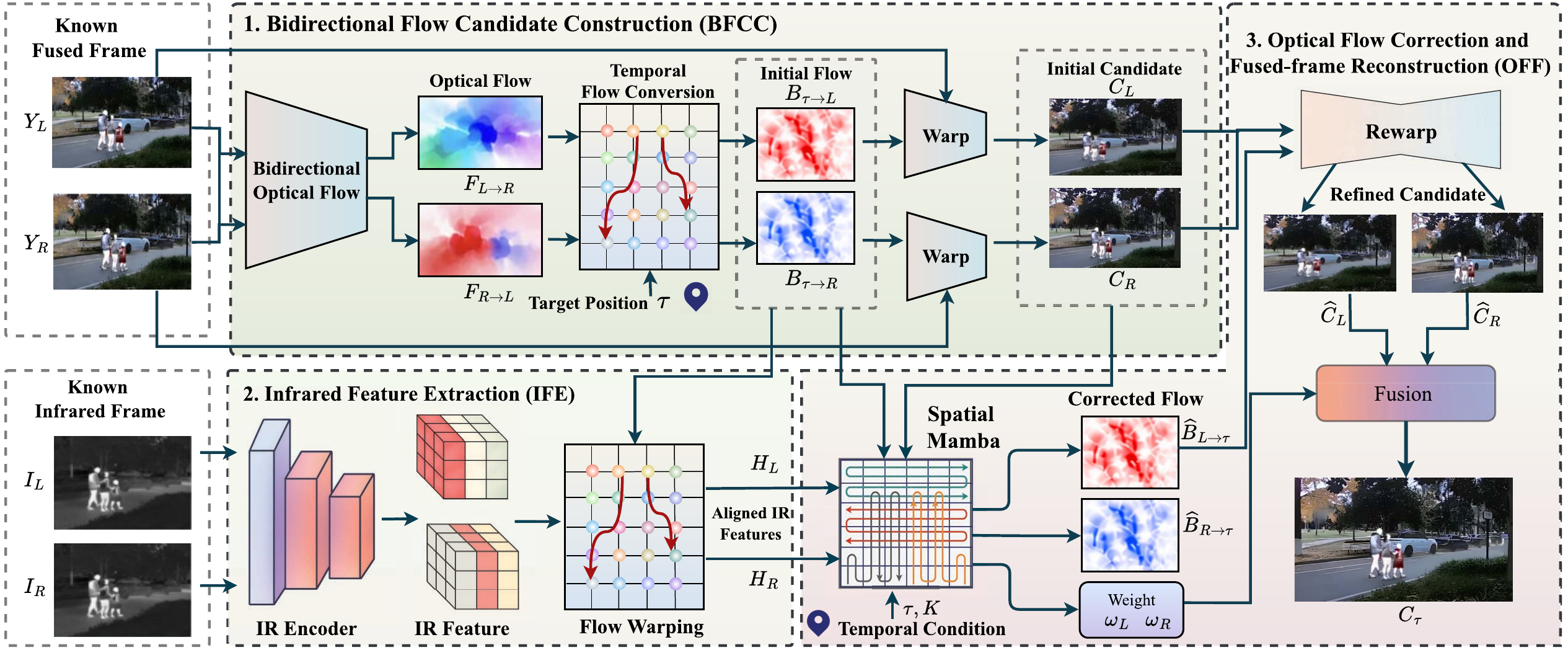} 
	\caption{Overall framework of the proposed OFIM. It consists of three stages: BFCC, IFE, and OFF.}
	\label{fig2}
\end{figure*}

\section{Related Work}

\textbf{Infrared and Visible Video Fusion.} IVVF aims to integrate infrared thermal information and visible texture details while maintaining temporal consistency. Since the two modalities provide complementary information and adjacent frames contain correlated motion, the key problem is how to jointly model cross-modal interactions and temporal dependencies \cite{FS-Diff, wang2025multi, liu2026symbiotic}. Existing methods have explored this problem from different perspectives. TemCoCo \cite{TemCoCo} uses visual and semantic branches to enhance cross-modal representations and introduces a temporal cooperative module to recover weak information from preceding frames. UniVF \cite{UniVF} employs multi-frame learning and optical-flow-based warping to align neighboring features with the current frame. VideoFusion \cite{VideoFusion} combines differential reinforcement and modality-guided fusion for cross-modal interaction, followed by bidirectional temporal co-attention to aggregate preceding and subsequent contexts. SDMFusion \cite{SDMFusion} incorporates a pretrained diffusion prior into a one-step fusion framework and uses a memory-augmented latent pipeline to align and propagate cross-frame features. Although these methods improve fusion quality and temporal consistency, they do not address fused-frame recovery when both source modalities are missing.

\textbf{Video Frame Interpolation.} Video frame interpolation aims to synthesize intermediate frames while maintaining motion and appearance continuity. VTinker \cite{VTinker} refines upsampled optical flow and maps selected clear texture blocks from the input frames onto an intermediate proxy. PerVFI \cite{PerVFI} combines asymmetric synergistic blending with a normalizing-flow generator to reduce blur caused by motion errors. Generative methods further model intermediate motion or frame distributions. MoMo \cite{MoMo} uses diffusion to generate intermediate bidirectional flows for subsequent frame synthesis. EDEN \cite{EDEN} introduces temporal attention and a start--end frame-difference embedding to handle large motion, while TLB-VFI \cite{TLBVFI} combines temporal-aware encoding with Brownian bridge diffusion for efficient temporal modeling. LDF-VFI \cite{LDFVFI} employs an autoregressive diffusion transformer to model entire video sequences and uses skip-concatenate sampling to reduce error accumulation. VFIMamba \cite{VFIMamba} and LC-Mamba \cite{LCMamba} employ state-space models for efficient inter-frame interaction. However, these methods target RGB videos and rely on ground-truth intermediate frames for training. They neither model infrared thermal responses and fusion appearance nor address the lack of unique physical ground truth for fused frames. 

\section{Methodology}
\label{sec:method}
Figure~\ref{fig2} shows OFIM with three stages: bidirectional flow candidate construction (BFCC), infrared feature extraction (IFE), optical flow correction and fused-frame reconstruction (OFF). Given the known fused and infrared frames before and after a missing sequence, BFCC computes two initial flows for each missing position and uses them to generate two candidate fused frames. IFE extracts infrared features from the known frames and aligns them with the candidates to provide thermal guidance. OFF uses the candidates, initial flows, aligned infrared features, and temporal conditions to predict flow corrections and candidate weights, which are used to reconstruct the missing fused frame. During training, we introduce a candidate-weight prior loss to regularize candidate blending weights and a bidirectional cross-reconstruction loss to supervise flow correction. Both losses use only the two known boundary fused frames.

\subsection{Bidirectional Flow Candidate Construction(BFCC)}

Let $Y_L$ and $Y_R$ denote the known fused frames before and after the missing sequence, respectively. Suppose that $K$ consecutive fused frames are missing. For the $k$-th missing frame, we define its relative temporal position as $\tau=k/(K+1)$. The value of $\tau$ specifies the temporal distance of the missing frame from the two known frames and is used to derive its initial sampling flows. BFCC first uses OpenCV DIS \cite{kroeger2016dis} to compute the optical flows in both directions between $Y_L$ and $Y_R$:
\begin{equation}
	F_{L\rightarrow R}=\Phi(Y_L,Y_R),\qquad
	F_{R\rightarrow L}=\Phi(Y_R,Y_L),
\end{equation}
where $\Phi(Y_L,Y_R)$ computes the flow from $Y_L$ to $Y_R$, while $\Phi(Y_R,Y_L)$ computes the reverse flow. The two flows describe pixel motion over the entire interval between $Y_L$ and $Y_R$. However, they establish correspondences only between the two known frames, whereas candidate construction requires sampling correspondences between position $\tau$ and each known frame. BFCC therefore applies a fixed-point flow conversion $\mathcal{P}(\cdot)$ to obtain two initial sampling flows and uses them to generate two candidate fused frames:
\begin{equation}
	\begin{aligned}
		B_{\tau\rightarrow L}
		&=\mathcal{P}(F_{L\rightarrow R},\tau),
		& C_L&=\mathcal{W}(Y_L,B_{\tau\rightarrow L}),\\
		B_{\tau\rightarrow R}
		&=\mathcal{P}(F_{R\rightarrow L},1-\tau),
		& C_R&=\mathcal{W}(Y_R,B_{\tau\rightarrow R}).
	\end{aligned}
	\label{eq:initial_candidates}
\end{equation}
Here, $B_{\tau\rightarrow L}$ specifies where each position in the missing frame samples content from $Y_L$, while $B_{\tau\rightarrow R}$ specifies where it samples content from $Y_R$. $\mathcal{W}(X,B)$ samples $X$ according to $B$. Accordingly, $C_L$ and $C_R$ are the candidate fused frames generated from $Y_L$ and $Y_R$, respectively. Since both candidates are generated directly from the observed fused frames, they preserve the original fusion appearance and provide a flow-based initialization for subsequent refinement.

\subsection{Infrared Feature Extraction (IFE)}

IFE uses a lightweight shared encoder $\mathcal{E}_I(\cdot)$ to extract infrared features from the known infrared frames before and after the missing sequence. The encoder contains two $3\times3$ convolutional layers, each followed by GroupNorm~\cite{wu2018group} and a SiLU activation, and outputs 32-channel feature maps. The shared parameters represent the two infrared frames in the same feature space. Specifically, let $I_L$ and $I_R$ denote the infrared frames corresponding to $Y_L$ and $Y_R$, respectively. Since the extracted features correspond to different temporal positions, IFE uses the initial sampling flows obtained by BFCC to align them with the missing frame. This alignment places the infrared features and candidate fused frames in the same spatial coordinate system:
\begin{equation}
	H_L=\mathcal{W}(\mathcal{E}_I(I_L),B_{\tau\rightarrow L}), \! H_R=\mathcal{W}(\mathcal{E}_I(I_R),B_{\tau\rightarrow R}).
\end{equation}
Here, $H_L$ and $H_R$ denote the infrared features aligned with the $k$-th missing frame. They provide thermal cues for OFF to correct the two initial sampling flows.
\subsection{Optical Flow Correction and Fused-Frame Reconstruction (OFF)}
OFF takes the candidate fused frames $C_L$ and $C_R$, the initial optical flows $B_{\tau\rightarrow L}$ and $B_{\tau\rightarrow R}$, the aligned infrared features $H_L$ and $H_R$, the relative position $\tau$, and the number of missing frames $K$ as inputs. These inputs provide fused appearance, initial motion, thermal cues, and temporal information. The temporal variables are spatially expanded and concatenated with the remaining inputs:
\begin{equation}
	Z_{\tau,K} =
	\operatorname{Cat}
	(
	C_L,C_R,
	B_{\tau\rightarrow L},
	B_{\tau\rightarrow R},
	H_L,H_R,
	\tau,K
	).
\end{equation}

OFF feeds $Z_{\tau,K}$ into a spatial Mamba network~\cite{gu2024mamba, NEURIPS2024_baa2da9a}. The network scans the features in both directions along the horizontal and vertical axes and combines the features from all directions. This allows each position to collect fused-frame, optical-flow, and infrared information from a wider spatial region, helping identify inaccurate motion correspondences. The network then predicts two flow corrections and candidate blending weights. The flow corrections refine the sampling positions, while the weights control the contributions of the refined candidates.

Notably, regions with little change in fused appearance are likely to remain stable and do not require flow correction. Modifying the flows in these regions may introduce unnecessary pixel shifts and damage stable backgrounds~\cite{11444837,jeong2024ocai,11629604}. We therefore restrict flow correction to regions outside the high-confidence static areas. This restriction protects reliable background content and focuses flow refinement on regions with evident appearance changes. The corresponding correction mask is defined as
\begin{equation}
	M_c(p)=\left[
	\frac{1}{C}\sum_{c=1}^{C}
	\left|Y_L(p,c)-Y_R(p,c)\right|
	>\epsilon
	\right],
\end{equation}
where $p$ denotes a pixel position, $C$ is the number of channels, and $\epsilon$ is the difference threshold. A value of one in $M_c$ indicates that flow correction is allowed at the position $p$.

The network $\mathcal{M}(\cdot)$ predicts two corrected sampling flows, $\widehat{B}_{\tau\rightarrow L}$ and $\widehat{B}_{\tau\rightarrow R}$, together with the normalized weights $w_L$ and $w_R$.
\begin{equation}
	\begin{aligned}
		(&\widehat{B}_{\tau\rightarrow L},
		\widehat{B}_{\tau\rightarrow R},
		w_L,w_R)
		=\mathcal{M}(Z_{\tau,K}, M_c(p)).
	\end{aligned}
\end{equation}

Based on the output from the network, OFF uses the corrected flows to warp the two known fused frames, generating two refined candidate frames $\widehat{C}_L$ and $\widehat{C}_R$:
\begin{equation}
	\widehat{C}_L=\mathcal{W}(Y_L,\widehat{B}_{\tau\rightarrow L}),\qquad
	\widehat{C}_R=\mathcal{W}(Y_R,\widehat{B}_{\tau\rightarrow R}).
\end{equation}

Finally, OFF combines the two refined candidates according to $w_L$ and $w_R$ to reconstruct the final fused frame $C_\tau$:
\begin{equation}
	C_\tau
	=
	w_L\widehat{C}_L
	+
	w_R\widehat{C}_R.
\end{equation}

\begin{table*}[!t]
	\centering
	\begingroup
	\small
	\setlength{\tabcolsep}{0pt}
	\renewcommand{\arraystretch}{0.92}
	\begin{tabularx}{\textwidth}{@{}>{\raggedright\arraybackslash}p{0.6in}*{16}{>{\centering\arraybackslash}X}@{}}
		\toprule
		& \multicolumn{4}{c}{VideoFusion} & \multicolumn{4}{c}{TemCoCo} & \multicolumn{4}{c}{MAVFusion} & \multicolumn{4}{c}{SDMFusion} \\
		\cmidrule(lr){2-5}\cmidrule(lr){6-9}\cmidrule(lr){10-13}\cmidrule(lr){14-17}
		\textbf{Method}
		& \shortstack{PSNR} & \shortstack{SSIM} & \shortstack{D-MAE$\downarrow$} & \shortstack{\quad DP}
		& \shortstack{PSNR} & \shortstack{SSIM} & \shortstack{D-MAE$\downarrow$} & \shortstack{\quad DP}
		& \shortstack{PSNR} & \shortstack{SSIM} & \shortstack{D-MAE$\downarrow$} & \shortstack{\quad DP}
		& \shortstack{PSNR} & \shortstack{SSIM} & \shortstack{D-MAE$\downarrow$} & \shortstack{\quad DP} \\
		\midrule
		\multicolumn{17}{c}{\bfseries M3SVD} \\
		\cmidrule{1-17}
		PerVFI & 34.196 & 0.973 & 0.027 & 28.314 & 31.309 & 0.963 & 0.037 & 25.863 & 30.547 & 0.945 & 0.038 & 25.317 & 30.838 & 0.944 & 0.037 & 25.659 \\
		LDF-VFI & 28.104 & 0.929 & 0.048 & 23.298 & 25.462 & 0.903 & 0.063 & 21.068 & 26.137 & 0.889 & 0.058 & 21.836 & 26.484 & 0.891 & 0.055 & 22.234 \\
		VTinker & \underline{35.414} & \underline{0.980} & \underline{0.022} & \underline{29.739} & \underline{32.342} & \underline{0.972} & \underline{0.030} & \underline{27.162} & \underline{31.453} & \textbf{0.956} & \underline{0.033} & \underline{26.396} & \underline{31.849} & \textbf{0.955} & 0.032 & 26.856 \\
		VFIMamba & 34.547 & 0.973 & 0.027 & 28.531 & 31.511 & 0.963 & 0.036 & 25.995 & 30.372 & 0.945 & 0.040 & 25.081 & 30.659 & 0.945 & 0.039 & 25.415 \\
		LC-Mamba & 34.803 & 0.974 & 0.027 & 28.760 & 31.694 & 0.964 & 0.036 & 26.162 & 30.467 & 0.946 & 0.040 & 25.168 & 30.749 & 0.946 & 0.038 & 25.497 \\
		TLB-VFI & 32.505 & 0.961 & 0.028 & 27.472 & 30.337 & 0.954 & 0.034 & 25.715 & 30.212 & 0.942 & 0.036 & 25.577 & 31.655 & 0.953 & \underline{0.031} & \underline{26.864} \\
		EDEN & 32.114 & 0.957 & 0.030 & 27.413 & 29.544 & 0.943 & 0.040 & 25.072 & 29.327 & 0.930 & 0.041 & 24.821 & 29.709 & 0.932 & 0.039 & 25.259 \\
		Ours & \textbf{37.383} & \textbf{0.981} & \textbf{0.019} & \textbf{31.640} & \textbf{33.806} & \textbf{0.972} & \textbf{0.027} & \textbf{28.569} & \textbf{32.159} & \underline{0.955} & \textbf{0.032} & \textbf{27.019} & \textbf{32.419} & \underline{0.955} & \textbf{0.031} & \textbf{27.384} \\
		\addlinespace[2pt]
		\midrule
		\multicolumn{17}{c}{\bfseries HDO} \\
		\cmidrule{1-17}
		PerVFI & 31.181 & 0.909 & 0.041 & 26.335 & 28.049 & 0.874 & 0.054 & 23.474 & 27.062 & 0.805 & 0.056 & 23.006 & 26.439 & 0.802 & 0.061 & 22.405 \\
		LDF-VFI & 29.114 & 0.895 & 0.048 & 25.086 & 25.925 & 0.843 & 0.065 & 22.077 & 25.467 & 0.768 & 0.068 & 21.859 & 24.900 & 0.767 & 0.073 & 21.319 \\
		VTinker & 31.695 & 0.910 & 0.036 & 27.023 & 28.196 & 0.872 & 0.050 & 23.736 & 26.968 & 0.800 & 0.055 & 22.998 & 26.350 & 0.798 & 0.060 & 22.404 \\
		VFIMamba & 31.482 & 0.911 & 0.040 & 26.610 & 28.169 & 0.872 & 0.053 & 23.557 & 27.102 & 0.804 & 0.057 & 22.978 & 26.412 & 0.802 & 0.061 & 22.322 \\
		LC-Mamba & 31.733 & 0.915 & 0.039 & 26.855 & 28.390 & 0.879 & 0.051 & 23.769 & \underline{27.300} & \underline{0.813} & 0.055 & 23.184 & \underline{26.639} & \underline{0.811} & 0.060 & 22.538 \\
		TLB-VFI & 30.423 & 0.896 & 0.036 & 26.348 & 27.414 & 0.853 & 0.049 & 23.425 & 26.758 & 0.785 & 0.055 & 22.982 & 26.320 & 0.790 & 0.058 & 22.537 \\
		EDEN & \underline{31.743} & \underline{0.917} & \underline{0.033} & \underline{27.669} & \underline{28.413} & \underline{0.882} & \underline{0.046} & \underline{24.411} & 27.174 & 0.808 & \underline{0.053} & \underline{23.521} & 26.569 & 0.805 & \textbf{0.057} & \underline{22.982} \\
		Ours & \textbf{33.174} & \textbf{0.927} & \textbf{0.031} & \textbf{28.539} & \textbf{29.237} & \textbf{0.890} & \textbf{0.046} & \textbf{24.754} & \textbf{27.634} & \textbf{0.816} & \textbf{0.053} & \textbf{23.668} & \textbf{27.008} & \textbf{0.813} & \underline{0.057} & \textbf{23.065} \\
		\bottomrule
	\end{tabularx}
	\endgroup
	\caption{Quantitative comparison on reconstruction-oriented metrics across two datasets and four fusion methods.}
	\label{tab1}
\end{table*}

\begin{table*}[!t]
	\centering
	\begingroup
	\small
	\setlength{\tabcolsep}{0pt}
	\begin{tabularx}{\textwidth}{@{}>{\raggedright\arraybackslash}p{0.6in}*{16}{>{\centering\arraybackslash}X}@{}}
		\toprule
		& \multicolumn{4}{c}{VideoFusion} & \multicolumn{4}{c}{TemCoCo} & \multicolumn{4}{c}{MAVFusion} & \multicolumn{4}{c}{SDMFusion} \\
		\cmidrule(lr){2-5}\cmidrule(lr){6-9}\cmidrule(lr){10-13}\cmidrule(lr){14-17}
		\textbf{Method} & VIF & $\mathrm{Q^{AB/F}}$ & $\mathrm{Q_Y}$ & $\mathrm{Q_{CB}}$ & VIF & $\mathrm{Q^{AB/F}}$ & $\mathrm{Q_Y}$ & $\mathrm{Q_{CB}}$& VIF & $\mathrm{Q^{AB/F}}$ & $\mathrm{Q_Y}$ & $\mathrm{Q_{CB}}$ & VIF & $\mathrm{Q^{AB/F}}$ & $\mathrm{Q_Y}$ & $\mathrm{Q_{CB}}$ \\
		\midrule
		\multicolumn{17}{c}{\bfseries M3SVD} \\
		\cmidrule{1-17}
		PerVFI & 0.244 & 0.510 & 0.721 & 0.494 & 0.238 & 0.537 & 0.758 & 0.542 & 0.306 & 0.607 & 0.812 & 0.564 & 0.276 & 0.562 & 0.741 & 0.522 \\
		LDF-VFI & 0.212 & 0.418 & 0.667 & 0.475 & 0.205 & 0.448 & 0.715 & 0.513 & 0.248 & 0.488 & 0.749 & 0.537 & 0.233 & 0.461 & 0.689 & 0.495 \\
		VTinker & \underline{0.250} & \underline{0.522} & \underline{0.736} & \underline{0.496} & \underline{0.245} & \underline{0.549} & \underline{0.774} & \underline{0.546} & \underline{0.316} & \underline{0.626} & \underline{0.831} & \underline{0.570} & \underline{0.284} & \underline{0.580} & 0.757 & 0.523 \\
		VFIMamba & 0.247 & 0.513 & 0.730 & 0.495 & 0.241 & 0.541 & 0.771 & 0.543 & 0.312 & 0.614 & 0.825 & 0.568 & 0.279 & 0.568 & 0.752 & 0.524 \\
		LC-Mamba & 0.247 & 0.514 & 0.731 & 0.494 & 0.241 & 0.541 & 0.771 & 0.543 & 0.313 & 0.616 & 0.826 & 0.569 & 0.280 & 0.571 & 0.754 & 0.524 \\
		TLB-VFI & 0.238 & 0.489 & 0.716 & 0.490 & 0.237 & 0.535 & 0.770 & 0.536 & 0.298 & 0.599 & 0.817 & 0.560 & 0.282 & 0.575 & \underline{0.757} & \underline{0.527} \\
		EDEN & 0.236 & 0.494 & 0.702 & 0.492 & 0.232 & 0.520 & 0.737 & 0.540 & 0.290 & 0.588 & 0.791 & 0.560 & 0.265 & 0.547 & 0.725 & 0.504 \\
		Ours & \textbf{0.253} & \textbf{0.525} & \textbf{0.738} & \textbf{0.499} & \textbf{0.247} & \textbf{0.554} & \textbf{0.779} & \textbf{0.549} & \textbf{0.325} & \textbf{0.636} & \textbf{0.835} & \textbf{0.578} & \textbf{0.289} & \textbf{0.586} & \textbf{0.761} & \textbf{0.531} \\
		\midrule
		\multicolumn{17}{c}{\bfseries HDO} \\
		\cmidrule{1-17}
		PerVFI & 0.186 & 0.343 & 0.518 & 0.446 & 0.177 & 0.355 & 0.546 & 0.477 & 0.226 & 0.449 & 0.611 & 0.508 & 0.205 & 0.400 & 0.570 & 0.487 \\
		LDF-VFI & 0.178 & 0.312 & 0.501 & 0.448 & 0.168 & 0.325 & 0.528 & 0.475 & 0.202 & 0.398 & 0.586 & 0.504 & 0.188 & 0.362 & 0.548 & 0.484 \\
		VTinker & \underline{0.190} & \underline{0.349} & \underline{0.525} & \underline{0.453} & 0.179 & \underline{0.360} & 0.545 & 0.483 & 0.231 & \underline{0.459} & 0.609 & \underline{0.514} & \underline{0.208} & \underline{0.408} & 0.569 & 0.493 \\
		VFIMamba & 0.186 & 0.337 & 0.501 & 0.434 & 0.177 & 0.350 & 0.527 & 0.460 & 0.231 & 0.442 & 0.592 & 0.488 & 0.206 & 0.395 & 0.556 & 0.468 \\
		LC-Mamba & 0.186 & 0.336 & 0.497 & 0.422 & 0.178 & 0.350 & 0.528 & 0.449 & \underline{0.232} & 0.443 & 0.594 & 0.477 & 0.208 & 0.396 & 0.560 & 0.458 \\
		TLB-VFI & 0.182 & 0.335 & 0.513 & 0.451 & 0.173 & 0.351 & 0.533 & \underline{0.483} & 0.225 & 0.450 & 0.598 & 0.514 & 0.207 & 0.406 & 0.566 & \textbf{0.496} \\
		EDEN & 0.189 & 0.340 & 0.520 & 0.449 & \underline{0.181} & 0.357 & \underline{0.553} & 0.478 & 0.228 & 0.449 & \underline{0.613} & 0.508 & 0.206 & 0.399 & \underline{0.572} & 0.486 \\
		Ours & \textbf{0.195} & \textbf{0.352} & \textbf{0.536} & \textbf{0.455} & \textbf{0.186} & \textbf{0.367} & \textbf{0.569} & \textbf{0.486} & \textbf{0.239} & \textbf{0.468} & \textbf{0.628} & \textbf{0.516} & \textbf{0.213} & \textbf{0.415} & \textbf{0.586} & \underline{0.494} \\
		\bottomrule
	\end{tabularx}
	\endgroup
	\caption{Quantitative comparison on fusion quality metrics.}
	\label{tab2}
\end{table*}

\subsection{Loss Function}
During training, we optimize the network using a bidirectional cross-reconstruction loss and candidate weight prior loss. Both objectives use only the known boundary frames, without using fused-frame targets at the missing positions.

\textbf{Bidirectional Cross-Reconstruction Loss.}
We reconstruct each known boundary frame using the refined candidate propagated from the opposite boundary. We first obtain the reverse flows by applying fixed-point inversion to the corrected sampling flows:
\begin{equation}
	Q_{L\rightarrow\tau}
	=
	\mathcal{I}(\widehat B_{\tau\rightarrow L}), Q_{R\rightarrow\tau}=\mathcal{I}(\widehat B_{\tau\rightarrow R}),
\end{equation}
where $\mathcal{I}(\cdot)$ denotes fixed-point flow inversion. We then use the right refined candidate $\widehat C_R$ to reconstruct $Y_L$ and the left refined candidate $\widehat C_L$ to reconstruct $Y_R$:
\begin{equation}
	\widetilde Y_L=	\mathcal{W}(\widehat C_R,Q_{L\rightarrow\tau}),
	\widetilde Y_R=\mathcal{W}(\widehat C_L, Q_{R\rightarrow\tau}).
\end{equation}
Using candidates propagated from the opposite boundaries avoids simple same-side reconstruction. The bidirectional cross-reconstruction loss is defined as
\begin{equation}
	\mathcal{L}_{\mathrm{cross}}=\frac{1}{2}[\mathcal{D}_{\rho}(\widetilde Y_L,Y_L)+ \mathcal{D}_{\rho}(\widetilde Y_R,Y_R)],
\end{equation}
where $\mathcal{D}_{\rho}$ denotes the average Charbonnier distance. Both distances are computed at positions that remain valid throughout the corresponding cross-warping path and lie within the mapped correction region.

\textbf{Candidate Weight Prior Loss.}
For a missing position $\tau$, temporal proximity provides a basic prior for candidate blending: the contribution of the left candidate generally decreases as $\tau$ increases, while that of the right candidate increases. We apply this prior within the correction region and modulate its strength according to the discrepancy between the two refined candidates. The corresponding spatial weight is defined as
\begin{equation}
	\begin{aligned}
		D_\tau(p)
		&=
		\frac{1}{N_c}
		\left\|
		\widehat C_L(p)-\widehat C_R(p)
		\right\|_1,\\
		A_\tau(p)
		&=
		\operatorname{sg}\!\left(M_c(p)\right)
		\odot
		\operatorname{clip}
		\left(
		\operatorname{sg}\!\left(D_\tau(p)\right),0,1
		\right),
	\end{aligned}
\end{equation}
where $N_c$ is the number of image channels, $D_\tau(p)$ denotes the average channel-wise difference between the two refined candidates, $A_\tau(p)$ denotes the spatial weight assigned to position $p$, and $\operatorname{sg}(\cdot)$ denotes the stop-gradient operation. The candidate weight prior loss is defined as
\begin{equation}
	\mathcal{L}_{\mathrm{weight}}
	=
	\mathcal{D}_{\rho}
	\left(
	w_L,\,
	1-\tau;\,
	A_\tau
	\right),
\end{equation}
where $\mathcal{D}_{\rho}(\cdot,\cdot;A_\tau)$ denotes
the weighted average Charbonnier distance normalized
by the sum of spatial weights.

The overall training objective is defined as
\begin{equation}
	\mathcal{L}
	=
	w_1\mathcal{L}_{\mathrm{weight}}
	+
	w_2\mathcal{L}_{\mathrm{cross}},
\end{equation}
where $w_1$ and $w_2$ balance the candidate weight
prior and bidirectional cross-reconstruction losses,
respectively.

\begin{figure*}[!t]
	\centering
	\includegraphics[width=1\textwidth]{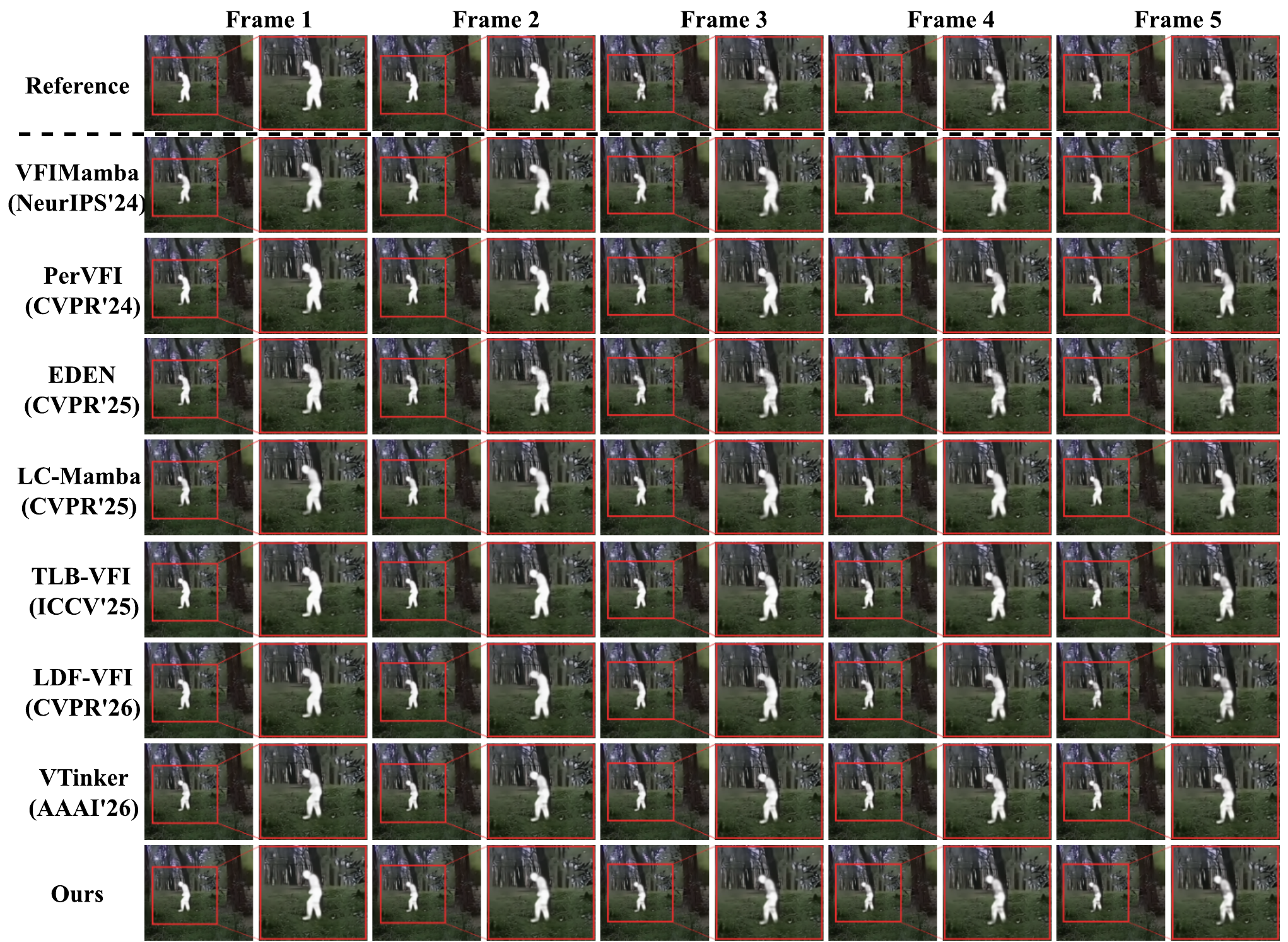} 
	\caption{Qualitative comparison of frame interpolation methods under five consecutive missing frames.}
	\label{fig3}
\end{figure*}

\section{Experimental Results}
\textbf{Setting.} We use AdamW with $w_1=0.02$, $w_2=1.0$, $256\times256$ crops, and a batch size of 10. We train for 40k iterations, sampling $K\in\{1,3,5,10\}$ with probabilities $(0.55,0.30,0.10,0.05)$, respectively. The learning rate increases to $2\times10^{-4}$ during a 1k-iteration warm-up, decays to $10^{-5}$ by iteration 32k following a cosine schedule, and remains constant thereafter. Experiments run on a machine with an RTX 4090 GPU, Xeon Platinum 8272CL CPUs, 188 GB RAM, and PyTorch 2.1.0.

\textbf{Dataset.}
We conduct experiments on two infrared-visible video datasets: M3SVD~\cite{VideoFusion} and HDO~\cite{RCVS}. These datasets contain diverse scenes and motion patterns for evaluating interpolation under different conditions. We generate fused videos using four IVVF methods: VideoFusion~\cite{VideoFusion}, TemCoCo~\cite{TemCoCo}, MAVFusion~\cite{MAVFusion}, and SDMFusion~\cite{SDMFusion}. These methods use different fusion architectures and produce different fusion appearances. We train OFIM only on the VideoFusion outputs from the M3SVD training set. All other fused videos are used exclusively for cross-dataset and cross-fusion-method evaluation.

\subsection{Comparison with State-of-the-Art Methods}
As no existing method is specifically designed for fused-frame interpolation, we select seven RGB VFI methods for comparison: PerVFI~\cite{PerVFI}, LDF-VFI~\cite{LDFVFI}, VTinker~\cite{VTinker}, VFIMamba~\cite{VFIMamba}, LC-Mamba~\cite{LCMamba}, TLB-VFI~\cite{TLBVFI}, and EDEN~\cite{EDEN}. Each test sample is constructed by removing $K$ consecutive fused frames from a complete sequence. Predictions are compared with the algorithm-specific fused frames, which are used only as evaluation references rather than ground truth.

\begin{table}[t]
	\centering
	\small
	\setlength{\tabcolsep}{1pt}
	\begin{tabular*}{\columnwidth}
		{@{\extracolsep{\fill}}lcccc@{}}
		\toprule
		Method
		& PSNR
		& SSIM
		& D-MAE$\downarrow$
		& DP \\
		\midrule
		
		Base flow
		& 37.113 & 0.9798 & 0.0197 & 31.381 \\
		
		w/o IR \& static protection
		& 36.967 & 0.9794 & 0.0200 & 31.234 \\
		
		w/o IR
		& 37.330 & 0.9808 & 0.0195 & 31.583 \\
		
		w/o static protection
		& 37.110 & 0.9798 & 0.0197 & 31.377 \\
		
		\midrule
		
		w/o $\mathcal{L}_{\mathrm{weight}}$
		& 37.329 & 0.9808 & 0.0195 & 31.584 \\
		
		w/o $\mathcal{L}_{\mathrm{cross}}$
		& \underline{37.367}
		& \underline{0.9808}
		& \underline{0.0195}
		& \underline{31.637} \\
		
		Default setup
		& \textbf{37.383}
		& \textbf{0.9809}
		& \textbf{0.0194}
		& \textbf{31.640} \\
		
		\bottomrule
	\end{tabular*}
	\caption{Quantitative results of ablation studies.}
	\label{tab:s1_formal_ablation}
\end{table}

\textbf{Quantitative Evaluation.} We evaluate interpolation performance using eight metrics: PSNR~\cite{HuynhThu2008PSNR}, SSIM~\cite{Wang2004SSIM}, Dynamic-PSNR (DP)~\cite{Ma2025BezierGS}, Dyn-MAE (D-MAE), VIF~\cite{Han2013VIF}, $Q^{AB/F}$~\cite{DCEvo}, $Q_Y$~\cite{QY}, and $Q_{CB}$~\cite{QCB}. We divide these metrics into two groups according to their evaluation objectives. Table~\ref{tab1} and Table~\ref{tab2} report reconstruction-oriented and fusion-oriented metrics respectively. All reported values are averaged over the two missing lengths \(K\in\{3,5\}\).

\textbf{Qualitative Evaluation.} Figure~\ref{fig3} presents qualitative comparisons for five consecutive missing frames, where the reference row shows the original fused frames removed for evaluation. OFIM more accurately reconstructs the moving-object locations, contours, and temporal changes in thermal intensity. In contrast, other methods exhibit pronounced thermal-intensity inconsistencies, producing overly uniform or distorted thermal regions. EDEN and LDF-VFI additionally suffer from noticeable boundary smearing and shape deformation. Figure~\ref{fig5} further plots the absolute pixel-wise errors between each reconstructed frame and its reference along the highlighted vertical line crossing the moving thermal object. Smaller and more concentrated error peaks indicate more accurate reconstruction of thermal intensity and object boundaries. These results demonstrate that OFIM more accurately reconstructs the motion, thermal variation, and spatial structure of the reference sequence.

\begin{figure*}[!t]
	\centering
	\includegraphics[width=1\textwidth]{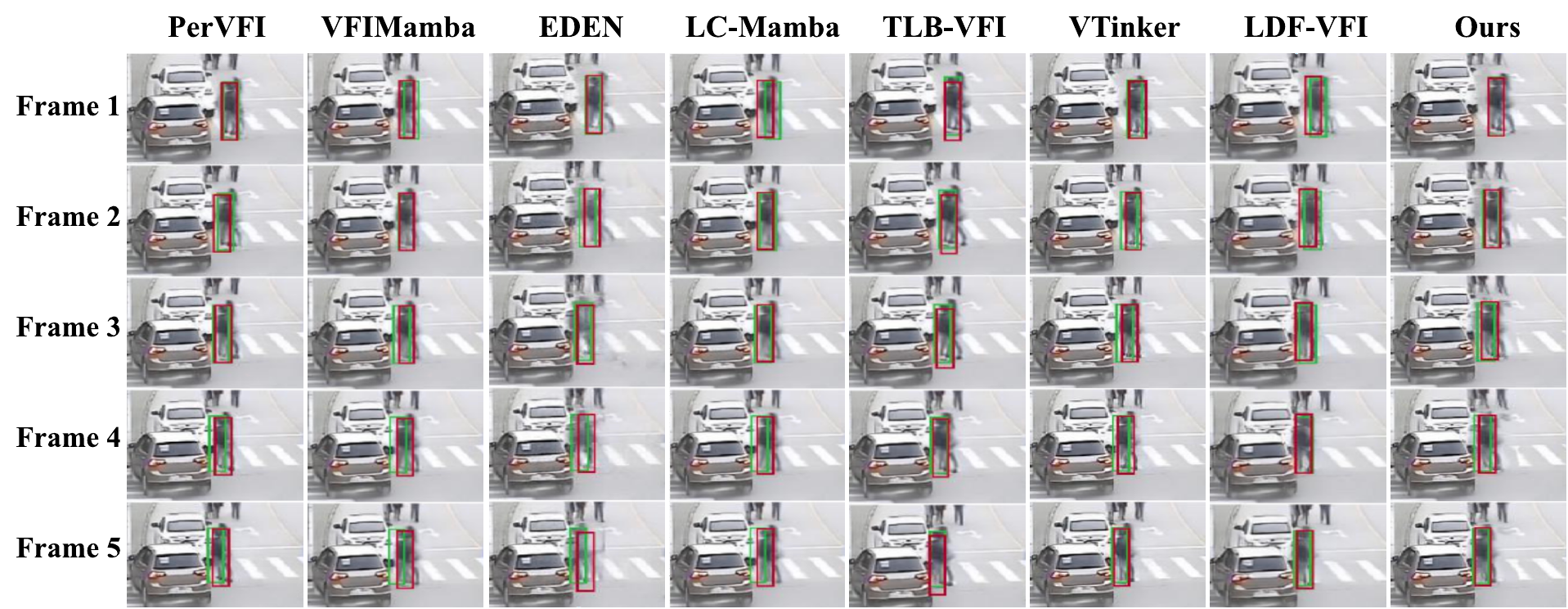}
	\caption{Target-tracking comparison with five consecutive missing fused frames. Green boxes indicate the target annotations, while red boxes indicate the tracking predictions. Greater overlap between the two boxes indicates more accurate tracking.}
	\label{fig4}
\end{figure*}

\begin{figure}[!t]
	\centering
	\includegraphics[width=1\columnwidth]{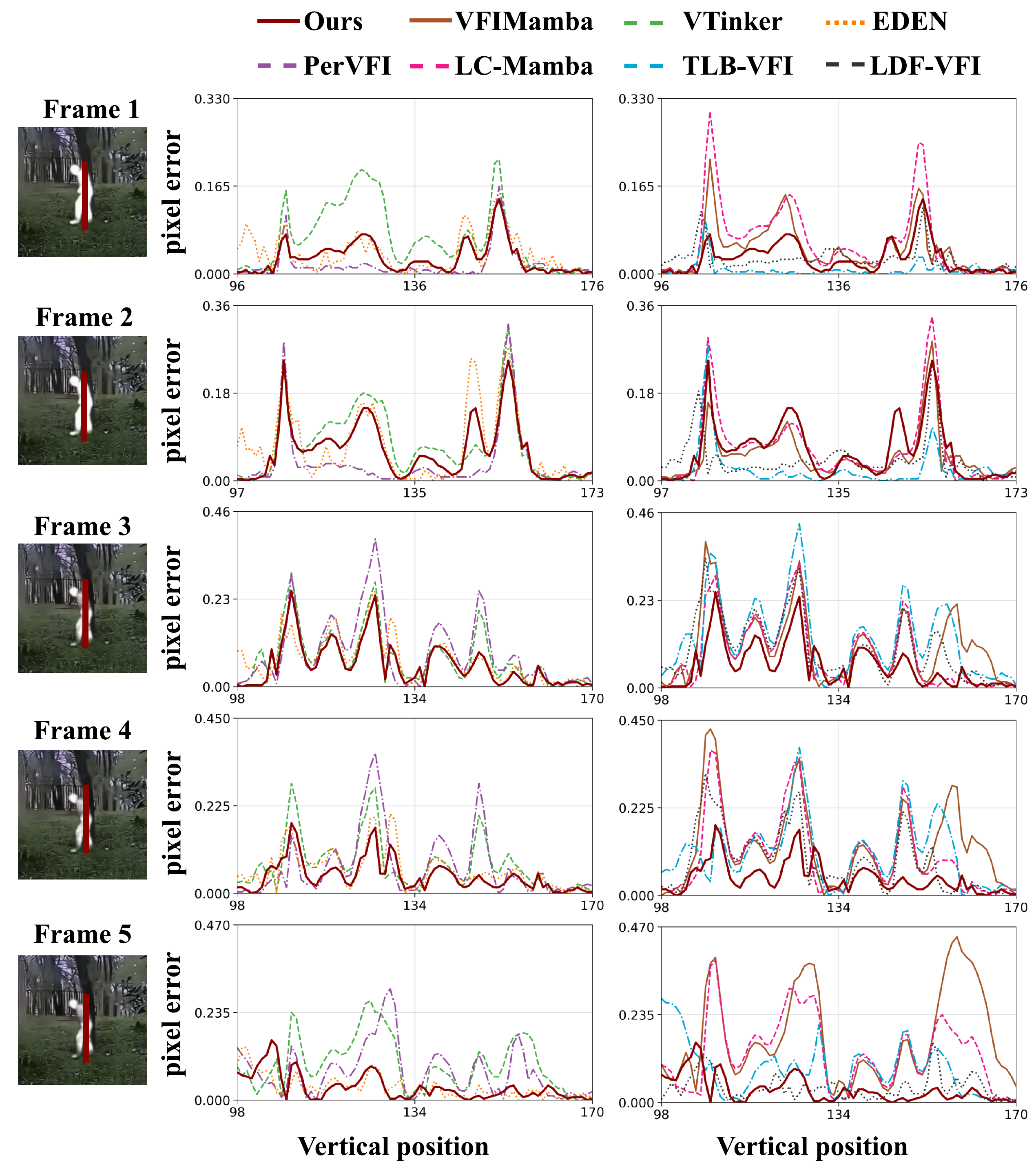}
	\caption{Qualitative comparison of reconstruction errors over five consecutive missing frames.}
	\label{fig5}
\end{figure}

\subsection{Extension Experiments}

\textbf{Ablation Studies.} Table~\ref{tab:s1_formal_ablation} evaluates the components and losses of OFIM. Base flow provides a strong initialization, while infrared guidance and static protection further improve local correction and preserve stable regions. Removing either training loss degrades performance, showing that candidate-weight regularization and cross-reconstruction are useful.

\begin{table}[t]
	\centering
	\begingroup
	\small
	\setlength{\tabcolsep}{1pt}
	\begin{tabular*}{\columnwidth}{@{\extracolsep{\fill}}lccc@{}}
		\toprule
		Method & Params (M)$\downarrow$ & GFLOPs$\downarrow$ & RT (ms/frame)$\downarrow$ \\
		\midrule
		PerVFI & \underline{13.925} & 275.283 & 68.226 \\
		LDF-VFI & 1610.688 & 398461.287 & 4068.232 \\
		VTinker & 60.645 & 384.821 & 36.478 \\
		VFIMamba & 16.793 & \underline{35.682} & 14.664 \\
		LC-Mamba & 16.169 & 127.833 & \underline{13.201} \\
		TLB-VFI & 46.739 & 924.906 & 818.418 \\
		EDEN & 157.882 & 527.283 & 184.263 \\
		Ours & \textbf{0.236} & \textbf{6.784} & \textbf{12.723} \\
		\bottomrule
	\end{tabular*}
	\endgroup
	\caption{Complexity and runtime comparison results.}
	\label{tab:runtime_efficiency}
\end{table}

\textbf{Complexity and Runtime Analysis.} We evaluate inference efficiency at $256\times256$ resolution using parameters, GFLOPs \cite{10030216}, and per-frame runtime (RT), with $K=5$. As shown in Table~\ref{tab:runtime_efficiency}, OFIM is more efficient because it corrects optical-flow errors instead of reconstructing missing fused frames from scratch. This design achieves the fewest parameters, lowest GFLOPs, and fastest runtime, making OFIM suitable for large-scale deployment.

\textbf{Object Tracking.} To evaluate whether the reconstructed fused frames benefit downstream vision tasks, we conduct target tracking on a held-out RGBT234 \cite{RGBT234} sequence with five consecutive missing frames. AQATrack~\cite{AQATrack} is applied to the sequences completed by all methods. As shown in Figure~\ref{fig4}, tracking on the sequences completed by OFIM yields more accurate object localization, indicating that OFIM better preserves appearance and motion information for downstream tracking.

\section{Conclusion}
We present OFIM, an optical-flow-driven frame interpolation model for infrared-visible video fusion. OFIM constructs bidirectional candidates from known fused frames to retain their fusion appearance and uses aligned infrared features to correct inaccurate optical flows. A candidate weight prior stabilizes candidate blending, while bidirectional cross-reconstruction provides reconstruction-based supervision for the corrected flows using only the known boundary frames. Experimental results demonstrate that OFIM achieves strong interpolation and fusion quality while maintaining high efficiency, making it suitable for practical deployment. 

However, under severe occlusion, if an object is not visible in boundary frames, OFIM cannot reconstruct it in the missing frames. Future work will explore the use of longer temporal context to improve frame interpolation under occlusion and nonlinear motion.

\section*{Acknowledgments}
This work was supported by the National Natural Science Foundation of China [No. 62401097]; the Natural Science Foundation of Liaoning Province (Doctoral Research Start-up Project) [No. 2025-BS-0266]; Fundamental Research Funds for Central Universities, Dalian Minzu University; Liaoning Province Applied Basic Research Program [2026JH2/101300163].

\bibliography{aaai2027}

@inproceedings{kroeger2016dis,
	author    = {Kroeger, Till and Timofte, Radu and Dai, Dengxin
	and Van Gool, Luc},
	title     = {Fast Optical Flow Using Dense Inverse Search},
	booktitle = {Computer Vision -- ECCV 2016},
	pages     = {471--488},
	year      = {2016},
	publisher = {Springer},
	doi       = {10.1007/978-3-319-46493-0_29}
}

@article{Tang2026DSPFusion,
	title={DSPFusion: Image Fusion via Degradation and Semantic Dual-Prior Guidance},
	author={Tang, Linfeng and Li, Chunyu and Wang, Yeda and Wang, Guoqing and Yuan, Yixuan and Ma, Jiayi},
	journal={IEEE Transactions on Image Processing},
	volume={35},
	pages={6331--6345},
	year={2026},
	doi={10.1109/TIP.2026.3700938}
}

@inproceedings{wu2018group,
	author    = {Wu, Yuxin and He, Kaiming},
	title     = {Group Normalization},
	booktitle = {Proceedings of the European Conference on Computer Vision},
	pages     = {3--19},
	year      = {2018}
}

@InProceedings{DCEvo,
	author    = {Liu, Jinyuan and Zhang, Bowei and Mei, Qingyun and Li, Xingyuan and Zou, Yang and Jiang, Zhiying and Ma, Long and Liu, Risheng and Fan, Xin},
	title     = {DCEvo: Discriminative Cross-Dimensional Evolutionary Learning for Infrared and Visible Image Fusion},
	booktitle = {Proceedings of the IEEE/CVF Conference on Computer Vision and Pattern Recognition (CVPR)},
	month     = {June},
	year      = {2025},
	pages     = {2226-2235}
}

@article{zhao2025spike,
	title={Spike camera optical flow estimation based on continuous spike streams},
	author={Zhao, Rui and Xiong, Ruiqin and Wang, Dongkai and Xuan, Shiyu and Zhang, Jian and Fan, Xiaopeng and Huang, Tiejun},
	journal={IEEE Transactions on Pattern Analysis and Machine Intelligence},
	year={2025},
	publisher={IEEE}
}

@inproceedings{gu2024mamba,
	author    = {Gu, Albert and Dao, Tri},
	title     = {{Mamba}: Linear-Time Sequence Modeling with Selective State Spaces},
	booktitle = {Proceedings of the First Conference on Language Modeling},
	year      = {2024},
	url       = {https://openreview.net/forum?id=tEYskw1VY2}
}

@article{li2026drfusion,
	title={DRFusion: Drift-Resilient Temporally Consistent Infrared-Visible Video Fusion},
	author={Li, Xingyuan and Xu, Haoyuan and Li, Shulin and Chen, Xiang and Jiang, Zhiying and Liu, Jinyuan},
	journal={arXiv preprint arXiv:2605.25775},
	year={2026}
}

@article{li2026loop,
	title={In-loop filtering using learned look-up tables for video coding},
	author={Li, Zhuoyuan and Li, Jiacheng and Li, Yao and Li, Jialin and Li, Li and Liu, Dong and Wu, Feng},
	journal={IEEE Transactions on Image Processing},
	volume={35},
	pages={11735--11750},
	year={2026},
	publisher={IEEE}
}

@ARTICLE{11515008,
	author={Li, Xilai and Liu, Huichun and Li, Xiaosong and Ye, Tao and Kuang, Zhenyu and Li, Huafeng},
	journal={IEEE Transactions on Image Processing}, 
	title={AWM-Fuse: Multi-Modality Image Fusion for Adverse Weather via Global and Local Text Perception}, 
	year={2026},
	volume={35},
	number={},
	pages={5151-5164}
}

@inproceedings{AQATrack,
	author    = {Xie, Jinxia and Zhong, Bineng and Mo, Zhiyi and Zhang, Shengping and Shi, Liangtao and Song, Shuxiang and Ji, Rongrong},
	title     = {Autoregressive Queries for Adaptive Tracking with Spatio-Temporal Transformers},
	booktitle = {Proceedings of the IEEE/CVF Conference on Computer Vision and Pattern Recognition},
	pages     = {19300--19309},
	year      = {2024}
}

@inproceedings{shang2023joint,
	title={Joint Video Multi-Frame Interpolation and Deblurring Under Unknown Exposure Time},
	author={Shang, Wei and Ren, Dongwei and Yang, Yi and Zhang, Hongzhi
	and Ma, Kede and Zuo, Wangmeng},
	booktitle={Proceedings of the IEEE/CVF Conference on Computer Vision
	and Pattern Recognition},
	pages={13935--13944},
	year={2023}
}

@article{zhang2025omnifuse,
	title={OmniFuse: Composite degradation-robust image fusion with language-driven semantics},
	author={Zhang, Hao and Cao, Lei and Zuo, Xuhui and Shao, Zhenfeng and Ma, Jiayi},
	journal={IEEE Transactions on Pattern Analysis and Machine Intelligence},
	volume={47},
	number={9},
	pages={7577--7595},
	year={2025}
}

@article{zhang2026dpafuse,
	title={DPAFuse: A dual-space probabilistic adversarial image fusion framework with robust coding embedding},
	author={Zhang, Hao and Gong, Meiqi and Wu, Douyu and Ma, Jiayi},
	journal={Fundamental Research},
	year={2026}
}

@ARTICLE{11162636,
	author={Tang, Linfeng and Li, Chunyu and Ma, Jiayi},
	journal={IEEE Transactions on Pattern Analysis and Machine Intelligence}, 
	title={Mask-DiFuser: A Masked Diffusion Model for Unified Unsupervised Image Fusion}, 
	year={2026},
	volume={48},
	number={1},
	pages={591-608}
}

@article{Tang2024C2RF,
	title={C2RF: Bridging Multi-modal Image Registration and Fusion via Commonality Mining and Contrastive Learning}, 
	author={Tang, Linfeng and Yan, Qinglong and Xiang, Xinyu and Fang, Leyuan and Ma, Jiayi},
	journal={International Journal of Computer Vision}, 
	year={2025},
	volume={133},
	pages={5262–5280},
}

@ARTICLE{FS-Diff,
	title={FS-Diff: Semantic guidance and clarity-aware simultaneous multimodal image fusion and super-resolution},
	author={Jie, Yuchan and Xu, Yushen and Li, Xiaosong and Zhou, Fuqiang and Lv, Jianming and Li, Huafeng},
	journal={Information Fusion},
	pages={103146},
	year={2025},
	publisher={Elsevier}
}

@ARTICLE{11360576,
	author={Wang, Zeyu and Yu, Shuang and Duan, Haoran and Wang, Shidong and Long, Yang and Shao, Ling},
	journal={IEEE Transactions on Image Processing}, 
	title={Rethinking Multi-Focus Image Fusion: An Input Space Optimization View}, 
	year={2026},
	volume={35},
	number={},
	pages={1321-1336}
}

@misc{wang2026,
	title={Beyond Spatial-Domain Supervision: A Relation Constrained Space for Multi-Modal Image Fusion}, 
	author={Zeyu Wang and Mingyu Ge and Haiyu Song and Haoran Duan},
	year={2026},
	eprint={2609.38968},
	archivePrefix={arXiv},
	primaryClass={cs.CV},
	url={https://arxiv.org/abs/2609.38968}, 
}

@article{wang2025multi,
	title={Multi-Text Guidance Is Important: Multi-Modality Image Fusion via Large Generative Vision-Language Model},
	author={Wang, Zeyu and Zhao, Libo and Zhang, Jizheng and Song, Rui and Song, Haiyu and Meng, Jiana and Wang, Shidong},
	journal={International Journal of Computer Vision},
	volume={133},
	pages={4646--4668},
	year={2025},
	publisher={Springer}
}

@article{RCVS,
	author    = {Xie, Housheng and Sang, Meng and Zhang, Yukuan and
	Yang, Yang and Zhao, Shan and Zhong, Jianbo},
	year      = {2024},
	title     = {{RCVS: A Unified Registration and Fusion Framework
	for Video Streams}},
	journal   = {IEEE Transactions on Multimedia},
	volume={26},
	pages     = {11031--11043},
	publisher = {IEEE},
	doi       = {10.1109/TMM.2024.3443673},
	url       = {https://ieeexplore.ieee.org/document/10636834},
}

@inproceedings{TemCoCo,
	author    = {Gong, Meiqi and Zhang, Hao and Yi, Xunpeng and
	Tang, Linfeng and Ma, Jiayi},
	year      = {2025},
	title     = {{TemCoCo: Temporally Consistent Multi-modal Video
	Fusion with Visual-Semantic Collaboration}},
	booktitle = {Proceedings of the IEEE/CVF International Conference
	on Computer Vision (ICCV)},
	pages     = {14326--14335},
	publisher = {IEEE},
}

@inproceedings{UniVF,
	author    = {Zhao, Zixiang and Bai, Haowen and Ke, Bingxin and
	Cui, Yukun and Deng, Lilun and Zhang, Yulun and
	Zhang, Kai and Schindler, Konrad},
	year      = {2025},
	title     = {A Unified Solution to Video Fusion:
	From Multi-Frame Learning to Benchmarking},
	booktitle = {Advances in Neural Information Processing Systems},
	volume    = {38},
	publisher = {Curran Associates, Inc.},
	url       = {https://papers.nips.cc/paper_files/paper/2025/hash/baaa7b5b5bbaadca5023e1ab909b8af5-Abstract-Conference.html},
}

@inproceedings{VideoFusion,
	author    = {Tang, Linfeng and Wang, Yeda and Gong, Meiqi and
	Li, Zizhuo and Deng, Yuxin and Yi, Xunpeng and
	Li, Chunyu and Xu, Han and Zhang, Hao and Ma, Jiayi},
	year      = {2026},
	title     = {{VideoFusion: A Spatio-Temporal Collaborative Network
	for Multi-modal Video Fusion}},
	booktitle = {Proceedings of the IEEE/CVF Conference on Computer
	Vision and Pattern Recognition (CVPR)},
	pages     = {19559--19569},
	publisher = {IEEE},
}

@inproceedings{SDMFusion,
	author    = {Liu, Jinyuan and Sun, Ludan and Ma, Tengyu and
	Yang, Chunyan and Jiang, Zhiying and Ma, Long and
	Liu, Risheng and Fan, Xin},
	year      = {2026},
	title     = {{Streaming Diffusion Model for Fast Infrared and
	Visible Video Fusion}},
	booktitle = {Proceedings of the IEEE/CVF Conference on Computer
	Vision and Pattern Recognition (CVPR)},
	pages     = {14305--14314},
	publisher = {IEEE},
}

@inproceedings{MAVFusion,
	title={MAVFusion: Efficient Infrared and Visible Video Fusion via Motion-Aware Sparse Interaction},
	author={Li, Xilai and Jiang, Weijun and Li, Xiaosong and Liu, Yang and Wang, Hongbin and Ye, Tao and Li, Huafeng and Tan, Haishu},
	booktitle={European Conference on Computer Vision},
	pages={641--658},
	year={2026},
	organization={Springer}
}

@article{VTinker,
	author  = {Wu, Chenyang and Fu, Jiayi and Guo, Chun-Le
	and Han, Shuhao and Li, Chongyi},
	title   = {{VTinker}: Guided Flow Upsampling and Texture Mapping
	for High-Resolution Video Frame Interpolation},
	journal = {Proceedings of the AAAI Conference on Artificial Intelligence},
	volume  = {40},
	number  = {13},
	pages   = {10638--10645},
	year    = {2026},
	doi     = {10.1609/aaai.v40i13.38037}
}

@inproceedings{EDEN,
	author    = {Zhang, Zihao and Chen, Haoran and Zhao, Haoyu and Lu, Guansong and Fu, Yanwei and Xu, Hang and Wu, Zuxuan},
	title     = {{EDEN}: Enhanced Diffusion for High-Quality Large-Motion Video Frame Interpolation},
	booktitle = {Proceedings of the IEEE/CVF Conference on Computer Vision and Pattern Recognition (CVPR)},
	pages     = {2105--2115},
	year      = {2025},
}

@inproceedings{TLBVFI,
	author    = {Lyu, Zonglin and Chen, Chen},
	title     = {{TLB-VFI}: Temporal-Aware Latent Brownian Bridge Diffusion for Video Frame Interpolation},
	booktitle = {Proceedings of the IEEE/CVF International Conference on Computer Vision (ICCV)},
	pages     = {16260--16269},
	year      = {2025},
}

@article{MoMo,
	author  = {Lew, Jaihyun and Choi, Jooyoung and Shin, Chaehun and Jung, Dahuin and Yoon, Sungroh},
	title   = {Disentangled Motion Modeling for Video Frame Interpolation},
	journal = {Proceedings of the AAAI Conference on Artificial Intelligence},
	volume  = {39},
	number  = {5},
	pages   = {4607--4615},
	year    = {2025},
	doi     = {10.1609/aaai.v39i5.32486},
}

@inproceedings{VFIMamba,
	author    = {Zhang, Guozhen and Liu, Chunxu and Cui, Yutao and Zhao, Xiaotong and Ma, Kai and Wang, Limin},
	title     = {{VFIMamba}: Video Frame Interpolation with State Space Models},
	booktitle = {Advances in Neural Information Processing Systems},
	volume    = {37},
	pages     = {107225--107248},
	year      = {2024},
	doi       = {10.52202/079017-3405},
}

@inproceedings{LCMamba,
	author    = {Jeong, Min Wu and Rhee, Chae Eun},
	title     = {{LC-Mamba}: Local and Continuous Mamba with Shifted Windows for Frame Interpolation},
	booktitle = {Proceedings of the IEEE/CVF Conference on Computer Vision and Pattern Recognition (CVPR)},
	pages     = {17671--17681},
	year      = {2025},
}

@INPROCEEDINGS{11444837,
	author={Wang, Zeyu and Zhang, Jizheng and Song, Haiyu and Ge, Mingyu and Wang, Jiayu and Duan, Haoran},
	booktitle={2025 IEEE/CVF International Conference on Computer Vision (ICCV)}, 
	title={Highlight What You Want: Weakly-Supervised Instance-Level Controllable Infrared-Visible Image Fusion}, 
	year={2025},
	volume={},
	number={},
	pages={12637-12647}
}

@inproceedings{jeong2024ocai,
	title={OCAI: Improving Optical Flow Estimation by Occlusion and Consistency Aware Interpolation},
	author={Jeong, Jisoo and Cai, Hong and Garrepalli, Risheek
	and Lin, Jamie Menjay and Hayat, Munawar and Porikli, Fatih},
	booktitle={Proceedings of the IEEE/CVF Conference on Computer Vision
	and Pattern Recognition},
	pages={19352--19362},
	year={2024}
}

@ARTICLE{11629604,
	author={Ge, Mingyu and Wang, Zeyu and Zhang, Jizheng and Song, Haiyu and Duan, Haoran and Ojha, Varun and Long, Yang},
	journal={IEEE Transactions on Multimedia}, 
	title={Common and Unique Representations for Multi-Focus Image Fusion: A Feature Decomposition Paradigm With Text-Driven Enhancement}, 
	year={2026},
	volume={28},
	number={},
	pages={12569-12582}
}

@article{HuynhThu2008PSNR,
	author  = {Huynh-Thu, Quan and Ghanbari, Mohammed},
	title   = {Scope of Validity of {PSNR} in Image/Video Quality Assessment},
	journal = {Electronics Letters},
	volume  = {44},
	number  = {13},
	pages   = {800--801},
	year    = {2008},
	doi     = {10.1049/el:20080522}
}

@article{Wang2004SSIM,
	author  = {Wang, Zhou and Bovik, Alan C. and Sheikh, Hamid R. and Simoncelli, Eero P.},
	title   = {Image Quality Assessment: From Error Visibility to Structural Similarity},
	journal = {IEEE Transactions on Image Processing},
	volume  = {13},
	number  = {4},
	pages   = {600--612},
	year    = {2004},
	doi     = {10.1109/TIP.2003.819861}
}

@article{Han2013VIF,
	author  = {Han, Yu and Cai, Yunze and Cao, Yin and Xu, Xiaoming},
	title   = {A New Image Fusion Performance Metric Based on Visual Information Fidelity},
	journal = {Information Fusion},
	volume  = {14},
	number  = {2},
	pages   = {127--135},
	year    = {2013},
	doi     = {10.1016/j.inffus.2011.08.002}
}

@INPROCEEDINGS{QY,
	author={Xiao, Bin and Wu, Haifeng and Bi, Xiuli},
	booktitle={2021 IEEE/CVF International Conference on Computer Vision (ICCV)}, 
	title={DTMNet: A Discrete Tchebichef Moments-based Deep Neural Network for Multi-focus Image Fusion},
	year={2021},
	pages={43-51}
	}

@InProceedings{QCB,
	author    = {Yang, Zengyi and Liu, Yu and Cheng, Juan and Zhu, Zhiqin and Zhang, Yafei and Li, Huafeng},
	title     = {Customized Fusion: A Closed-Loop Dynamic Network for Adaptive Multi-Task-Aware Infrared-Visible Image Fusion},
	booktitle = {Proceedings of the IEEE/CVF Conference on Computer Vision and Pattern Recognition (CVPR)},
	year      = {2026},
	pages     = {188-198}
}

@inproceedings{Ma2025BezierGS,
	author    = {Ma, Zipei and Jiang, Junzhe and Chen, Yurui and Zhang, Li},
	title     = {{BezierGS}: Dynamic Urban Scene Reconstruction
	with Bezier Curve Gaussian Splatting},
	booktitle = {Proceedings of the IEEE/CVF International Conference
	on Computer Vision},
	pages     = {25519--25528},
	year      = {2025}
}

@InProceedings{PerVFI,
	author    = {Wu, Guangyang and Tao, Xin and Li, Changlin and Wang, Wenyi and Liu, Xiaohong and Zheng, Qingqing},
	title     = {Perception-Oriented Video Frame Interpolation via Asymmetric Blending},
	booktitle = {Proceedings of the IEEE/CVF Conference on Computer Vision and Pattern Recognition (CVPR)},
	month     = {June},
	year      = {2024},
	pages     = {2753--2762}
}

@InProceedings{LDFVFI,
	author    = {Peng, Xinyu and Li, Han and Huang, Yuyang and Zheng, Ziyang and Wang, Yaoming and Chen, Xin and Dai, Wenrui and Li, Chenglin and Zou, Junni and Xiong, Hongkai},
	title     = {Towards Holistic Modeling for Video Frame Interpolation with Auto-regressive Diffusion Transformers},
	booktitle = {Proceedings of the IEEE/CVF Conference on Computer Vision and Pattern Recognition (CVPR)},
	month     = {June},
	year      = {2026},
	pages     = {11448-11458}
}

@InProceedings{MetaFusion,
	author    = {Zhao, Wenda and Xie, Shigeng and Zhao, Fan and He, You and Lu, Huchuan},
	title     = {MetaFusion: Infrared and Visible Image Fusion via Meta-Feature Embedding From Object Detection},
	booktitle = {Proceedings of the IEEE/CVF Conference on Computer Vision and Pattern Recognition (CVPR)},
	month     = {June},
	year      = {2023},
	pages     = {13955-13965}
}

@INPROCEEDINGS{10030216,
	author={Jin, Xin and Wu, Longhai and Shen, Guotao and Chen, Youxin and Chen, Jie and Koo, Jayoon and Hahm, Cheul-Hee},
	booktitle={2023 IEEE/CVF Winter Conference on Applications of Computer Vision (WACV)}, 
	title={Enhanced Bi-directional Motion Estimation for Video Frame Interpolation}, 
	year={2023},
	volume={},
	number={},
	pages={5038-5046}
}

@article{liu2026symbiotic,
	title={Symbiotic evolutionary learning for task-adaptive infrared and visible image fusion},
	author={Liu, Jinyuan and Zhang, Bowei and Sun, Ludan and Li, Xingyuan and Ma, Long and Liu, Risheng and Fan, Xin},
	journal={IEEE Transactions on Pattern Analysis and Machine Intelligence},
	year={2026},
	publisher={IEEE}
}

@article{liu2026degradation,
	title={Degradation-aware Infrared Image Super-Resolution},
	author={Liu, Jinyuan and Zhang, Bin and Zhang, Liming and Xue, Xinwei and Jiang, Zhiying and Li, Xingyuan},
	journal={IEEE Transactions on Image Processing},
	year={2026},
	publisher={IEEE}
}

@inproceedings{NEURIPS2024_baa2da9a,
	author = {Liu, Yue and Tian, Yunjie and Zhao, Yuzhong and Yu, Hongtian and Xie, Lingxi and Wang, Yaowei and Ye, Qixiang and Jiao, Jianbin and Liu, Yunfan},
	booktitle = {Advances in Neural Information Processing Systems},
	pages = {103031--103063},
	publisher = {Curran Associates, Inc.},
	title = {VMamba: Visual State Space Model},
	volume = {37},
	year = {2024}
}

@INPROCEEDINGS{10377419,
	author={Wu, Guangyang and Liu, Xiaohong and Luo, Kunming and Liu, Xi and Zheng, Qingqing and Liu, Shuaicheng and Jiang, Xinyang and Zhai, Guangtao and Wang, Wenyi},
	booktitle={2023 IEEE/CVF International Conference on Computer Vision (ICCV)}, 
	title={AccFlow: Backward Accumulation for Long-Range Optical Flow}, 
	year={2023},
	volume={},
	number={},
	pages={12085-12094}
}

@article{RGBT234,
	title = {RGB-T object tracking: Benchmark and baseline},
	journal = {Pattern Recognition},
	volume = {96},
	pages = {106977},
	year = {2019},
	issn = {0031-3203},
	author = {Chenglong Li and Xinyan Liang and Yijuan Lu and Nan Zhao and Jin Tang},
}


\end{document}